\documentclass[runningheads]{llncs}
\usepackage[T1]{fontenc}
\usepackage{pifont}
\usepackage{newtxtext}       % 
\usepackage[varvw]{newtxmath}       % selects Times Roman as basic font

\usepackage{xurl}
\usepackage{graphicx}
\usepackage{booktabs}
\usepackage{makecell}
\usepackage[table]{xcolor}
\usepackage{longtable}
\begin{document}
\title{CoRefact: Compute-Efficient Claim Extraction from Prose, Tables, and Everything in Between}
\titlerunning{CoRefact: Claim Extraction from Prose and Tables}
\author{Jyotin Goel \and
Krati Saxena \and
Bhaskarjit Sarmah \and
Stefano Pasquali}
\authorrunning{J. Goel et al.}
\institute{Domyn\\
\email{jyotin.goel@domyn.com, krati.saxena@domyn.com,\\
bhaskarjit.sarmah@domyn.com, stefano.pasquali@domyn.com}}

% Springer Heidelberg, Europaplatz 3, 69115 Heidelberg, Germany
% ABC Institute, Ruprecht-Karls-University Heidelberg, Heidelberg, Germany\\
\maketitle        
% \titlerunning{CoRefact: Claim Extraction}% typeset the header of the contribution
% d
\begin{abstract}
LLM-based information systems in regulated domains must produce answers that auditors can verify. This calls for claim-level auditing, where each response is split into atomic claims that are checked individually. Existing claim extraction methods fall short here in two ways. They assume plain prose, but enterprise answers mix prose, tables, lists and everything in between. They are also costly, consuming many tokens per response. We present CoRefact, a compute-efficient claim extraction method that resolves coreferences across prose and tables, so that every claim stands on its own regardless of the format it came from. To evaluate extraction beyond prose, we also introduce CoRefact Bench, a benchmark of responses that mix prose, tables and lists. In controlled experiments on CoRefact Bench and existing benchmarks, we compare CoRefact with seven extraction methods (FActScore, SAFE, Claimify, AFaCTA, Factcheck-GPT, VeriScore and DnD) on open models from 0.6B to 550B parameters. At every model scale, CoRefact is competitive with the strongest baselines in extraction quality while using substantially fewer tokens. These results suggest that claim extraction can be a practical, governable component of LLM-based information systems, providing the foundation for downstream verification and an affordable way for regulated organisations to meet the auditing expectations of regulations such as the EU AI Act.

\end{abstract}

\section{Introduction}

\begin{figure}[t]
\centering
\includegraphics[width=\textwidth]{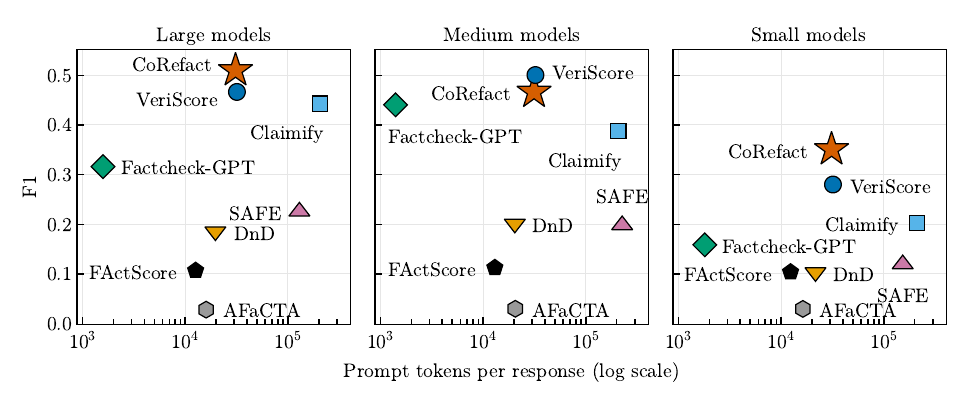}
\caption{Extraction quality against cost on CoRefact Bench, by model scale. Each point is a method's mean F1 and mean prompt tokens per response over the four extraction models of that scale (Tables~\ref{tab:permodel} and~\ref{tab:cost}). CoRefact attains the highest F1 among Large and Small models at about 31k tokens per response, comparable to VeriScore and about 7$\times$ below Claimify.}
\label{fig:qualitycost}
\end{figure}
 
Large language models (LLMs) are increasingly embedded in enterprise information systems, where they answer questions over contracts, regulatory filings, financial statements and internal knowledge bases. In regulated domains such as finance, a fluent answer is not enough; it must also be verifiable. For LLM-based information systems, auditability is therefore a requirement that the system must meet by design, not a property checked after deployment. The EU AI Act classifies systems such as creditworthiness assessment as high-risk and requires them to support record-keeping, transparency towards deployers and effective human oversight. In practice, this means that an auditor must be able to trace each statement in a generated answer back to the evidence that supports it.
 
A common way to make such tracing tractable is \emph{claim-level auditing}: a response is decomposed into atomic claims, and each claim is verified independently against a source of evidence ~\cite{min-etal-2023-factscore,wei2024longformfactualitylargelanguage,song-etal-2024-veriscore}. Claim extraction is the first step of this pipeline, and its errors propagate downstream. A claim that is never extracted is never verified. A claim that is extracted but not self-contained, such as ``it increased by 12\%'', cannot be checked against evidence because the subject and time period are missing. The quality of extraction therefore places an upper bound on the quality of any verification built on top of it.
 
Existing extraction methods fall short of enterprise requirements in two ways. \textbf{First, they assume prose.} Enterprise answers routinely combine running text with tables, bullet lists and key--value blocks. A table cell reading ``12.4\%'' only becomes a verifiable claim once it is combined with its row header, its column header and the entity introduced in the surrounding prose. Methods that segment a response into sentences and process each one in isolation lose these cross-format references. \textbf{Second, they are costly.} Many methods invoke the LLM once per sentence or chain several stages, such as decontextualisation, decomposition and checking~\cite{wanner2024dndscoredecontextualizationdecompositionfactuality,metropolitansky-larson-2025-towards}. Token usage therefore grows with response length. At enterprise volumes, the cost of auditing an answer can rival the cost of generating it. The cost matters more in regulated settings, where data-residency constraints often favour smaller, self-hosted models over large hosted APIs.
 
We present \textbf{CoRefact}, a claim extraction method designed to close both gaps at once. CoRefact first resolves coreferences across the whole response, linking pronouns, table cells, list items and headers to the entities they refer to. It then extracts claims from this resolved representation. Because the context needed to make a claim self-contained has already been attached, claims drawn from tables and lists are as verifiable as those drawn from prose, which raises recall on structured content without inflating claim counts. Because resolution happens once per response rather than once per sentence, CoRefact needs a fixed number of LLM calls regardless of response length. It also uses far fewer prompt tokens than methods that repeat the context for every sentence or stage.
 
To evaluate extraction beyond prose, we introduce \textbf{CoRefact Bench}, a compact claim decomposition benchmark of 130 responses and 3,583 gold atomic claims spanning finance, science, general knowledge and tables. Almost half of its claims come from table rows. It therefore stresses the structured, numeric content that finance depends on and that most claim extraction benchmarks omit. A strict one-to-one matching judge scores exact-fact agreement, so bundled or partial claims receive no credit.
 
We compare CoRefact with seven established extraction methods: FActScore~\cite{min-etal-2023-factscore}, SAFE~\cite{wei2024longformfactualitylargelanguage}, Claimify~\cite{metropolitansky-larson-2025-towards}, AFaCTA~\cite{ni-etal-2024-afacta}, Factcheck-GPT~\cite{wang2024factcheckbenchfinegrainedevaluationbenchmark}, VeriScore~\cite{song-etal-2024-veriscore} and DnD~\cite{wanner2024dndscoredecontextualizationdecompositionfactuality}. All eight methods run on the same 32 open models from 14 families, including Qwen, Llama, Gemma, Nemotron, GPT-OSS, GLM and DeepSeek, ranging from 0.5B to 550B parameters. CoRefact consistently outperforms the baselines across this range at a fraction of their token cost, which makes it a practical choice for deployment as a routine auditing control. Fig.~\ref{fig:qualitycost} summarises this quality cost trade-off at each model scale.
 
Our contributions are as follows:
\begin{enumerate}
  \item \textbf{CoRefact}, a new claim extraction method that resolves coreferences across prose, tables and lists before extraction, producing self-contained claims in a fixed number of LLM calls (Sect.~\ref{sec:method}).
  \item \textbf{CoRefact Bench}, a benchmark of 3,583 gold atomic claims, almost half drawn from table rows, scored with a strict one-to-one matching judge (Sect.~\ref{sec:dataset}).
  \item A large-scale benchmark of CoRefact and seven extraction methods on 32 open models from 14 families, from 0.5B to 550B parameters, showing that CoRefact delivers the best extraction quality per token across model families and scales (Sect.~\ref{sec:results}).
\end{enumerate}

\section{Related Work}\label{sec:related}
 
Claim extraction methods for LLM output share a common skeleton. They split a response into sentences, process each sentence with one or more LLM calls, and then, in most cases, repair the resulting claims so that each one can be understood on its own. We focus on prompt-based extraction methods, which run on any instruction-following LLM without task-specific training; fine-tuned extractors are discussed in Sect.~\ref{sec:limitations}. Our baselines follow the comparison set of Claimify~\cite{metropolitansky-larson-2025-towards}, namely SAFE, AFaCTA, Factcheck-GPT, VeriScore and DnD, to which we add FActScore as the method that introduced atomic-fact decomposition. Below, the seven methods are grouped by how they make claims self-contained, followed by an explanation of how CoRefact departs from this shared skeleton.
 
\paragraph{Per-sentence decomposition.} FActScore~\cite{min-etal-2023-factscore} splits a generation into sentences and prompts an LLM separately for each one, breaking it into atomic facts, i.e.\ short statements that each carry one piece of information. It was developed and evaluated on biographies. VeriScore~\cite{song-etal-2024-veriscore} keeps one call per sentence but passes up to three preceding sentences and one following sentence as context, and extracts only verifiable claims. The authors present this context window as a replacement for a separate revision step. AFaCTA~\cite{ni-etal-2024-afacta} works at the same granularity but asks a different question: whether each sentence contains a factual claim. It calibrates its confidence through consistency across three predefined reasoning paths, and was developed on political speech.
 
\paragraph{Extraction followed by repair.} SAFE~\cite{wei2024longformfactualitylargelanguage} first splits each sentence into individual facts. It then revises each fact to be self-contained by replacing vague references, such as pronouns, with the entities they refer to in the response, and finally checks each fact's relevance. DnD~\cite{wanner2024dndscoredecontextualizationdecompositionfactuality} combines the two steps: in a single LLM call per sentence, it produces both the decomposed subclaims and a decontextualised version of each. The authors' motivation is that running decomposition and decontextualisation in sequence doubles the number of calls.
 
\paragraph{Multi-stage pipelines.} Factcheck-GPT~\cite{wang2024factcheckbenchfinegrainedevaluationbenchmark} splits a response into sentences, decontextualises them, decomposes them into atomic claims, and identifies which claims are check-worthy before retrieving evidence. Claimify~\cite{metropolitansky-larson-2025-towards} splits text with NLTK and attaches the surrounding sentences, together with metadata such as headers, as context. It then runs three LLM stages per sentence: selection of verifiable content, disambiguation, and decomposition. Sentences whose ambiguity cannot be resolved from context are discarded.
 
\paragraph{Positioning CoRefact.} All seven methods treat the sentence as the unit of extraction, which has two consequences.
 
The first concerns structured content. A markdown table row is not a sentence: it has no subject or verb, and its meaning is spread across its row header, its column header and the prose that introduces the table. A sentence splitter either merges such a table into one malformed unit or separates cells from their headers. The existing repair mechanisms only see text near the sentence being processed. These include SAFE's per-fact revision, DnD's joint decontextualisation, VeriScore's window and Claimify's disambiguation. None of them recovers a header many lines above. Claimify's use of headers as metadata comes closest to handling structure, but table rows still pass through the sentence splitter.
 
The second concerns cost. LLM calls grow with the number of sentences (FActScore, VeriScore, AFaCTA, DnD), with sentences multiplied by stages (Claimify, Factcheck-GPT), or with the number of extracted facts (SAFE's revision step).
 
Resolving references is therefore not new in itself; five of the seven methods do it in some form. CoRefact differs in \emph{when} and \emph{over what}. It resolves references once, before extraction, over the whole response and across prose, tables and lists. The other methods resolve them during or after extraction, within a sentence and its neighbours. This one design choice is the source of both CoRefact's coverage of structured content and its fixed number of LLM calls.
 
% \section{Dataset}\label{sec:dataset}

\section{Dataset}\label{sec:dataset}

Existing claim extraction benchmarks are built from prose or reduce answers to sentences. FActScore~\cite{min-etal-2023-factscore} uses biographies, LongFact~\cite{wei2024longformfactualitylargelanguage} uses long-form answers to open-domain prompts, and Factcheck-Bench~\cite{wang2024factcheckbenchfinegrainedevaluationbenchmark} annotates ChatGPT answers sentence by sentence. The Claimify dataset~\cite{metropolitansky-larson-2025-towards} does use answers from a commercial search assistant, but it splits them on newlines and with a sentence tokenizer, then labels each sentence for whether it contains a claim. Any table or list structure is therefore flattened before annotation. Answers from deployed LLM assistants and agents typically open with a direct answer and support it with a table of figures, a bulleted breakdown, or both. CoRefact Bench is built to test claim extraction under these conditions, with gold claims annotated at the level of table rows and list items (Table~\ref{tab:benchmarks}).

\paragraph{Sources and domains.} CoRefact Bench combines three kinds of material: answers taken from real LLM agent traces,i.e. outputs of deployed information systems, answers written or annotated by finance subject-matter experts (SMEs), and question--answer pairs built on fourteen published QA datasets. The published datasets span four domains. Finance comprises FinQA~\cite{chen-etal-2021-finqa}, ConvFinQA~\cite{chen2022convfinqaexploringchainnumerical}, TAT-QA~\cite{zhu-etal-2021-tat}, FinanceBench~\cite{islam2023financebenchnewbenchmarkfinancial} and SECQUE~\cite{benyoash-etal-2025-secque}. Science comprises PubMedQA~\cite{jin-etal-2019-pubmedqa} and ScienceQA~\cite{lu2022learnexplainmultimodalreasoning}. General knowledge comprises SQuAD~\cite{rajpurkar-etal-2016-squad}, PopQA~\cite{mallen-etal-2023-trust} and TruthfulQA~\cite{lin-etal-2022-truthfulqa}. Tables comprises TabFact~\cite{chen2020tabfactlargescaledatasettablebased}, FeTaQA~\cite{nan-etal-2022-fetaqa}, INFOTABS~\cite{gupta-etal-2020-infotabs} and SEM-TAB-FACTS~\cite{wang-etal-2021-semeval}. Across all three sources, answers take the form a deployed assistant would produce: a direct answer supported by markdown tables and lists. A subset of answers is pure prose and serves as a control.

\paragraph{Format composition.} CoRefact Bench contains 3,583 gold atomic claims and 94 markdown tables. Of the claims, 1,655 (46.2\%) come from table rows, 1,307 (36.5\%) from prose sentences, and 621 (17.3\%) from list items. By domain, there are 1,474 finance claims, 883 table-domain claims, 622 science claims and 604 general-knowledge claims. Answers average 211 words. Tables appear in every domain, not only the table subset, so structured content is spread across the benchmark rather than confined to one slice.

\paragraph{Gold claims.} Gold claims are produced in three steps. First, each answer is segmented into units: a prose sentence, a table row or a list item. Second, each unit is decomposed into atomic claims, each stating a single fact. Third, every claim is made self-contained by resolving its references against the rest of the answer. Pronouns and other references in prose are replaced by the entities they refer to. Table cells are combined with their row and column headers and with the entity the table describes. List items are tied to the statement that introduces the list. Three SMEs then audited the resulting claims, with an average pairwise Cohen’s $\kappa$ of 0.70, which conventionally indicates substantial agreement.

\paragraph{Scoring.} We score extraction against the gold claims, following the reference-based evaluation used in prior work. FActScore~\cite{min-etal-2023-factscore} validated its automatic decomposition by having annotators revise it, and found that they split 18\% and merged 34\% of the automatically generated facts. Factcheck-Bench~\cite{wang2024factcheckbenchfinegrainedevaluationbenchmark} compares automatic decompositions with human-annotated claims sentence by sentence. Claimify~\cite{metropolitansky-larson-2025-towards} reports precision, recall and F1 for coverage at the sentence and element level, and Ullrich et al.~\cite{ullrich2025claimextractionfactcheckingdata} measure the \emph{Focus} and \emph{Coverage} of predicted claims against a reference claim set. Other methods evaluate without a reference: DnD~\cite{wanner2024dndscoredecontextualizationdecompositionfactuality} reports DecompScore, the average number of supported subclaims per passage, and VeriScore~\cite{song-etal-2024-veriscore} relies on pairwise human preference against SAFE. Our protocol follows the precision, recall and F1 formulation but is stricter. A judge model matches extracted claims to gold claims one-to-one and requires exact-fact agreement, so a bundled or partial claim earns no credit. Precision is the fraction of extracted claims matched to a gold claim, recall is the fraction of gold claims matched, and F1 is their harmonic mean (Sect.~\ref{sec:results}).

 % preamble: \usepackage{pifont}
\newcommand{\cmark}{\ding{51}}
\newcommand{\xmark}{\ding{55}}

\begin{table}[t]
\centering
\caption{Comparison of claim extraction benchmarks. \emph{Gold claims}: reference atomic claims are provided. \emph{Row} / \emph{Item}: gold annotations are made at the level of table rows / list items rather than sentences.}
\label{tab:benchmarks}
\scriptsize
\setlength{\tabcolsep}{4pt}
\renewcommand{\arraystretch}{1.15}
\begin{tabular}{@{}l l r c l c c@{}}
\toprule
Benchmark & Domain & Size & Gold claims & Unit & Row & Item \\
\midrule
FActScore~\cite{min-etal-2023-factscore} & Biographies & 505 resp. & \cmark & Sentence & \xmark & \xmark \\
LongFact~\cite{wei2024longformfactualitylargelanguage} & Open domain & 2,280 prompts & \xmark & -- & \xmark & \xmark \\
Factcheck-Bench~\cite{wang2024factcheckbenchfinegrainedevaluationbenchmark} & Open-domain QA & 678 claims & \cmark & Sentence & \xmark & \xmark \\
Claimify~\cite{metropolitansky-larson-2025-towards} & Open-domain QA & 6,490 sent. & \xmark & Sentence & \xmark & \xmark \\
\midrule
\rowcolor{gray!15}
\textbf{CoRefact Bench (ours)} & \makecell[l]{\textbf{Finance, science,}\\\textbf{general knowledge,}\\\textbf{tables}} & \textbf{3,583 claims} & \cmark & \makecell[l]{\textbf{Sentence,}\\\textbf{table row,}\\\textbf{list item}} & \cmark & \cmark \\
\bottomrule
\end{tabular}
\end{table}
 
% \section{Method}\label{sec:method}
\section{Method}\label{sec:method}

\begin{figure}[t]
\centering
% Place the exported vector PDF at figures/corefact_pipeline.pdf.
% Until the file exists, a framed placeholder is shown instead.
\includegraphics[width=\textwidth]{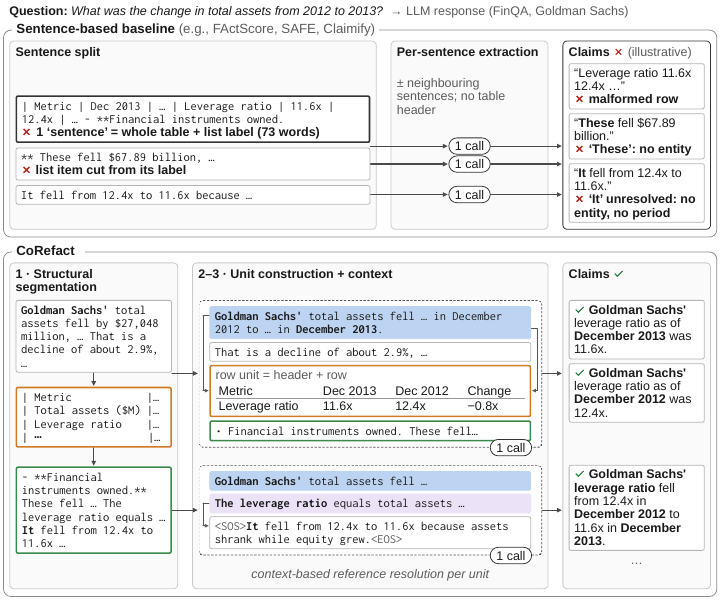}%
\caption{Claim extraction on a CoRefact Bench response (FinQA, Goldman Sachs). \emph{Top:} a sentence-based baseline splits the response with a sentence tokenizer, which merges the whole table and a list label into one 73-word ``sentence'' and cuts list items from their labels, so the table reaches the extractor as a single malformed sentence. \emph{Bottom:} CoRefact separates tables from prose, pairs each row with its header, and resolves references within each call from the surrounding prose. The lead sentence supplies the entity and periods for the row, and the preceding sentence resolves ``It'', so every claim is self-contained.}
\label{fig:pipeline}
\end{figure}

\subsection{Overview}\label{sec:method-overview}
Given a question $q$ and a response $r$ that mixes prose, tables and lists, CoRefact returns a set of atomic, self-contained claims $C$. Inspired by VeriScore~\cite{song-etal-2024-veriscore}, CoRefact keeps a text-local interface: each extraction call sees one target unit together with a small amount of surrounding context, not the whole response. Our contributions lie in what the units are and what context each unit receives. CoRefact segments the response by structure, separating prose from tables before any sentence splitting; it treats each table row, paired with its header, as an extraction unit; and it gives table rows cross-format context drawn from the surrounding prose.We design CoRefact as a component of such an audit pipeline: it must cover the formats in which enterprise answers are written, keep every claim traceable to its location in the response (Sect. 4.2), and run at a predictable cost on models that organisations can host themselves.

Formally, $r$ is segmented into an ordered sequence of units $u_1, \dots, u_K$. For each unit, CoRefact builds a context $c(u_i)$ and makes one extraction call that returns claims $C_i = f(q, c(u_i), u_i)$. After post-processing, $C = \bigcup_i C_i$. Because references are resolved within each call from $c(u_i)$, we call this mechanism \emph{context-based reference resolution per unit}. The rest of this section describes structural segmentation (Sect.~\ref{sec:method-seg}), unit construction (Sect.~\ref{sec:method-units}), and context assembly and extraction (Sect.~\ref{sec:method-extract}).

\subsection{Structural Segmentation}\label{sec:method-seg}
Before any sentence splitting, CoRefact locates the tables in $r$ and splits the response into an ordered sequence of blocks, each of which is either prose or a table. Markdown and HTML tables are detected from their syntax, and the text between tables, before the first and after the last, forms the prose blocks. Block order and character offsets are preserved, so every claim can be traced back to its location in the response. This traceability is what an auditor needs when checking a claim against its source.

This step matters because sentence tokenisers are not designed for tables. Applied to a raw response, a tokeniser either merges a table into one malformed ``sentence'' or breaks it at arbitrary punctuation, separating cells from their headers. This is what happens in the sentence-based baselines (Sect.~\ref{sec:related}). Segmenting first ensures that prose reaches the sentence splitter and tables reach a row-level procedure (Sect.~\ref{sec:method-units}).

\subsection{Unit Construction}\label{sec:method-units}
\paragraph{Prose units.} Each prose block is split into sentences. All prose sentences, taken in document order and excluding tables, form the prose sequence $S = (s_1, \dots, s_L)$, which supplies context for every unit. Sentences longer than $\tau$ words become extraction targets. Shorter ones, such as headings or lead-ins like ``Key figures:'', serve only as context. List items are treated as prose: they are split by the same sentence splitter and receive the same windowed context.

\paragraph{Row units.} Each table is split into rows, and every data row is paired with the table's header row to form one unit. A row therefore always arrives with the names of its columns. Without its header, a cell such as ``306,222'' carries no meaning.

\subsection{Context Assembly and Extraction}\label{sec:method-extract}
Each unit is extracted in a single call that sees the question $q$, the unit marked as the target, and a context $c(u_i)$. Reference resolution happens inside this call: claims are extracted from the target only and made self-contained by replacing references with the entities and time periods given in the context.

\paragraph{Prose context.} The context of a prose sentence $s_j$ is a window of up to $n$ preceding and $m$ following sentences from $S$, with the target marked between \texttt{<SOS>} and \texttt{<EOS>}; $n$ and $m$ are hyperparameters. The lead sentence $s_1$ is prepended whenever it falls outside the window. Assistant responses typically follow an answer-first structure, so the lead sentence usually names the entity and period that later sentences refer to only implicitly.

\paragraph{Row context.} A table row needs context from outside its table, because a row has no subject and no period of its own. A row's context is built in the same way as for prose, but around its table rather than around the row: the $n$ prose sentences before the table and the $m$ prose sentences after it, plus the lead sentence $s_1$ when it falls outside this window. The sentences before a table typically introduce what it shows, and the sentences after it often interpret it. Both help disambiguate the row's columns and values. Every row of a table receives the same context, which keeps rows consistent with one another.

\paragraph{Extraction.} For each unit, the model extracts verifiable atomic claims from the target only, using the context solely to make each claim self-contained. For row units, it also reads each column in light of what the table describes, states a dependent value (such as a score) together with the cells it depends on, and copies values exactly, without hedging.

\section{Results}\label{sec:results}

\begin{table}[p]
\centering
\caption{Per-model results on CoRefact Bench. For each extraction model, the first row gives F1 and the second the recall on gold claims from table rows (R$_{\text{tab}}$). Best value per row in bold}
\label{tab:permodel}
\scriptsize
\setlength{\tabcolsep}{2.1pt}
\renewcommand{\arraystretch}{1.2}
\begin{tabular}{@{}p{2.75cm} cccccccc@{}}
\toprule
Model & FActScore & SAFE & Claimify & AFaCTA & FC-GPT & VeriScore & DnD & \textbf{CoRefact} \\
\midrule
\multicolumn{9}{@{}l}{\textbf{Large}} \\
Nemotron-3-Ultra \hfill {\tiny F1} & 0.106 & 0.250 & 0.485 & 0.027 & 0.408 & 0.488 & 0.188 & \cellcolor{gray!15}\textbf{0.516} \\
\hfill {\tiny R$_{\text{tab}}$} & 0.095 & 0.244 & 0.497 & 0.001 & 0.311 & 0.537 & 0.123 & \cellcolor{gray!15}\textbf{0.590} \\
\addlinespace[3pt]
Nemotron-3-Super \hfill {\tiny F1} & 0.113 & 0.219 & 0.418 & 0.031 & 0.287 & 0.430 & 0.251 & \cellcolor{gray!15}\textbf{0.494} \\
\hfill {\tiny R$_{\text{tab}}$} & 0.073 & 0.156 & 0.421 & 0.001 & 0.232 & 0.419 & 0.181 & \cellcolor{gray!15}\textbf{0.556} \\
\addlinespace[3pt]
gpt-oss-120b \hfill {\tiny F1} & 0.097 & 0.198 & 0.462 & 0.026 & 0.339 & 0.460 & 0.259 & \cellcolor{gray!15}\textbf{0.508} \\
\hfill {\tiny R$_{\text{tab}}$} & 0.060 & 0.207 & 0.433 & 0.000 & 0.332 & 0.462 & 0.311 & \cellcolor{gray!15}\textbf{0.592} \\
\addlinespace[3pt]
DeepSeek-V4.1 \hfill {\tiny F1} & 0.111 & 0.236 & 0.407 & 0.028 & 0.230 & 0.488 & 0.044 & \cellcolor{gray!15}\textbf{0.522} \\
\hfill {\tiny R$_{\text{tab}}$} & 0.065 & 0.217 & 0.430 & 0.001 & 0.202 & 0.502 & 0.004 & \cellcolor{gray!15}\textbf{0.593} \\
\addlinespace[3pt]
\midrule
\multicolumn{9}{@{}l}{\textbf{Medium}} \\
Gemma-4-31B \hfill {\tiny F1} & 0.114 & 0.247 & 0.493 & 0.032 & 0.458 & 0.510 & 0.276 & \cellcolor{gray!15}\textbf{0.547} \\
\hfill {\tiny R$_{\text{tab}}$} & 0.056 & 0.277 & 0.491 & 0.001 & 0.396 & 0.549 & 0.338 & \cellcolor{gray!15}\textbf{0.651} \\
\addlinespace[3pt]
Qwen3.8-27B \hfill {\tiny F1} & 0.120 & 0.229 & 0.475 & 0.030 & 0.502 & 0.528 & 0.174 & \cellcolor{gray!15}\textbf{0.538} \\
\hfill {\tiny R$_{\text{tab}}$} & 0.086 & 0.223 & 0.475 & 0.001 & 0.441 & 0.598 & 0.190 & \cellcolor{gray!15}\textbf{0.633} \\
\addlinespace[3pt]
GLM-5.3-Flash \hfill {\tiny F1} & 0.106 & 0.145 & 0.188 & 0.030 & 0.484 & \textbf{0.524} & 0.084 & \cellcolor{gray!15}0.467 \\
\hfill {\tiny R$_{\text{tab}}$} & 0.076 & 0.327 & 0.427 & 0.000 & 0.418 & 0.575 & 0.028 & \cellcolor{gray!15}\textbf{0.640} \\
\addlinespace[3pt]
gpt-oss-20b \hfill {\tiny F1} & 0.110 & 0.172 & 0.393 & 0.027 & 0.318 & \textbf{0.440} & 0.270 & \cellcolor{gray!15}0.314 \\
\hfill {\tiny R$_{\text{tab}}$} & 0.059 & 0.146 & 0.353 & 0.001 & 0.266 & \textbf{0.408} & 0.224 & \cellcolor{gray!15}0.069 \\
\addlinespace[3pt]
\midrule
\multicolumn{9}{@{}l}{\textbf{Small}} \\
Domyn-Edge-4B \hfill {\tiny F1} & 0.079 & 0.107 & 0.083 & 0.031 & 0.175 & 0.275 & 0.126 & \cellcolor{gray!15}\textbf{0.340} \\
\hfill {\tiny R$_{\text{tab}}$} & 0.018 & 0.089 & 0.240 & 0.001 & 0.058 & 0.180 & 0.049 & \cellcolor{gray!15}\textbf{0.385} \\
\addlinespace[3pt]
Qwen3-4B-Instruct \hfill {\tiny F1} & 0.117 & 0.166 & 0.362 & 0.029 & 0.303 & 0.409 & 0.073 & \cellcolor{gray!15}\textbf{0.472} \\
\hfill {\tiny R$_{\text{tab}}$} & 0.066 & 0.098 & 0.367 & 0.000 & 0.243 & 0.345 & 0.010 & \cellcolor{gray!15}\textbf{0.502} \\
\addlinespace[3pt]
SmolLM3-3B \hfill {\tiny F1} & 0.107 & 0.113 & 0.165 & 0.028 & 0.071 & 0.263 & 0.099 & \cellcolor{gray!15}\textbf{0.333} \\
\hfill {\tiny R$_{\text{tab}}$} & 0.044 & 0.037 & 0.160 & 0.002 & 0.011 & 0.207 & 0.045 & \cellcolor{gray!15}\textbf{0.399} \\
\addlinespace[3pt]
Qwen3-1.7B \hfill {\tiny F1} & 0.112 & 0.092 & 0.201 & 0.030 & 0.085 & 0.173 & 0.115 & \cellcolor{gray!15}\textbf{0.258} \\
\hfill {\tiny R$_{\text{tab}}$} & 0.048 & 0.019 & 0.146 & 0.001 & 0.022 & 0.118 & 0.063 & \cellcolor{gray!15}\textbf{0.279} \\
\addlinespace[3pt]
\bottomrule
\end{tabular}
\end{table}

\begin{table}[p]
\centering
\caption{Per-model extraction cost on CoRefact Bench. For each extraction model: LLM calls per response, prompt tokens per response, and the quality-per-cost score $S = \text{F1}/\log_{10}(\text{prompt tokens})$. Best $S$ per model in bold}
\label{tab:cost}
\scriptsize
\setlength{\tabcolsep}{3.4pt}
\renewcommand{\arraystretch}{1.05}
\begin{tabular}{@{}l cccccccc@{}}
\toprule
Model / metric & FActScore & SAFE & Claimify & AFaCTA & FC-GPT & VeriScore & DnD & \textbf{CoRefact} \\
\midrule
\multicolumn{9}{@{}l}{\textbf{Large}} \\
\multicolumn{9}{@{}l}{\emph{Nemotron-3-Ultra}} \\
\quad Calls & 13.2 & 103.1 & 100.7 & 41.9 & 2.6 & 11.0 & 7.7 & \cellcolor{gray!15}10.4 \\
\quad Tokens & 12.6k & 118.6k & 201.1k & 13.7k & 1.5k & 31.7k & 19.2k & \cellcolor{gray!15}30.7k \\
\quad $S$ & 0.026 & 0.049 & 0.091 & 0.007 & \textbf{0.129} & 0.108 & 0.044 & \cellcolor{gray!15}0.115 \\
\addlinespace[3pt]
\multicolumn{9}{@{}l}{\emph{Nemotron-3-Super}} \\
\quad Calls & 12.9 & 96.1 & 103.5 & 41.5 & 2.6 & 11.0 & 7.7 & \cellcolor{gray!15}10.4 \\
\quad Tokens & 12.4k & 110.5k & 206.9k & 16.7k & 1.4k & 31.7k & 19.2k & \cellcolor{gray!15}30.7k \\
\quad $S$ & 0.028 & 0.043 & 0.079 & 0.007 & 0.091 & 0.096 & 0.059 & \cellcolor{gray!15}\textbf{0.110} \\
\addlinespace[3pt]
\multicolumn{9}{@{}l}{\emph{gpt-oss-120b}} \\
\quad Calls & 12.9 & 138.8 & 101.2 & 41.9 & 2.1 & 11.0 & 7.7 & \cellcolor{gray!15}10.4 \\
\quad Tokens & 12.8k & 166.7k & 205.3k & 17.8k & 1.3k & 32.1k & 20.1k & \cellcolor{gray!15}31.1k \\
\quad $S$ & 0.024 & 0.038 & 0.087 & 0.006 & 0.109 & 0.102 & 0.060 & \cellcolor{gray!15}\textbf{0.113} \\
\addlinespace[3pt]
\multicolumn{9}{@{}l}{\emph{DeepSeek-V4.1}} \\
\quad Calls & 12.9 & 102.1 & 105.6 & 41.9 & 3.8 & 11.0 & 7.7 & \cellcolor{gray!15}10.4 \\
\quad Tokens & 12.8k & 122.5k & 212.5k & 15.8k & 2.1k & 32.1k & 20.1k & \cellcolor{gray!15}31.1k \\
\quad $S$ & 0.027 & 0.046 & 0.076 & 0.007 & 0.069 & 0.108 & 0.010 & \cellcolor{gray!15}\textbf{0.116} \\
\addlinespace[3pt]
\midrule
\multicolumn{9}{@{}l}{\textbf{Medium}} \\
\multicolumn{9}{@{}l}{\emph{Gemma-4-31B}} \\
\quad Calls & 12.9 & 119.9 & 100.0 & 41.9 & 2.2 & 11.0 & 7.7 & \cellcolor{gray!15}10.4 \\
\quad Tokens & 13.6k & 147.3k & 204.3k & 15.2k & 1.4k & 32.9k & 21.0k & \cellcolor{gray!15}31.9k \\
\quad $S$ & 0.028 & 0.048 & 0.093 & 0.008 & \textbf{0.146} & 0.113 & 0.064 & \cellcolor{gray!15}0.121 \\
\addlinespace[3pt]
\multicolumn{9}{@{}l}{\emph{Qwen3.8-27B}} \\
\quad Calls & 12.9 & 109.8 & 101.0 & 41.9 & 2.2 & 11.0 & 7.7 & \cellcolor{gray!15}10.4 \\
\quad Tokens & 12.8k & 132.9k & 203.9k & 15.3k & 1.4k & 32.1k & 20.1k & \cellcolor{gray!15}31.1k \\
\quad $S$ & 0.029 & 0.045 & 0.089 & 0.007 & \textbf{0.160} & 0.117 & 0.040 & \cellcolor{gray!15}0.120 \\
\addlinespace[3pt]
\multicolumn{9}{@{}l}{\emph{GLM-5.3-Flash}} \\
\quad Calls & 12.9 & 389.6 & 109.0 & 45.0 & 2.3 & 11.0 & 7.7 & \cellcolor{gray!15}10.4 \\
\quad Tokens & 12.8k & 471.1k & 219.4k & 35.9k & 1.4k & 32.1k & 20.1k & \cellcolor{gray!15}31.1k \\
\quad $S$ & 0.026 & 0.026 & 0.035 & 0.007 & \textbf{0.154} & 0.116 & 0.020 & \cellcolor{gray!15}0.104 \\
\addlinespace[3pt]
\multicolumn{9}{@{}l}{\emph{gpt-oss-20b}} \\
\quad Calls & 12.9 & 126.8 & 100.0 & 42.0 & 2.5 & 11.0 & 7.7 & \cellcolor{gray!15}10.4 \\
\quad Tokens & 12.8k & 152.5k & 203.5k & 15.9k & 1.4k & 32.1k & 20.1k & \cellcolor{gray!15}31.1k \\
\quad $S$ & 0.027 & 0.033 & 0.074 & 0.006 & \textbf{0.101} & 0.098 & 0.063 & \cellcolor{gray!15}0.070 \\
\addlinespace[3pt]
\midrule
\multicolumn{9}{@{}l}{\textbf{Small}} \\
\multicolumn{9}{@{}l}{\emph{Domyn-Edge-4B}} \\
\quad Calls & 12.9 & 193.2 & 101.2 & 46.4 & 4.0 & 11.0 & 7.7 & \cellcolor{gray!15}10.4 \\
\quad Tokens & 12.8k & 252.7k & 208.5k & 16.2k & 2.2k & 32.1k & 20.1k & \cellcolor{gray!15}31.1k \\
\quad $S$ & 0.019 & 0.020 & 0.016 & 0.007 & 0.052 & 0.061 & 0.029 & \cellcolor{gray!15}\textbf{0.076} \\
\addlinespace[3pt]
\multicolumn{9}{@{}l}{\emph{Qwen3-4B-Instruct}} \\
\quad Calls & 11.7 & 112.6 & 102.0 & 41.9 & 3.0 & 11.0 & 7.7 & \cellcolor{gray!15}10.4 \\
\quad Tokens & 11.6k & 136.0k & 205.5k & 16.0k & 1.7k & 32.1k & 20.1k & \cellcolor{gray!15}31.1k \\
\quad $S$ & 0.029 & 0.032 & 0.068 & 0.007 & 0.094 & 0.091 & 0.017 & \cellcolor{gray!15}\textbf{0.105} \\
\addlinespace[3pt]
\multicolumn{9}{@{}l}{\emph{SmolLM3-3B}} \\
\quad Calls & 13.1 & 102.0 & 105.3 & 41.8 & 3.9 & 11.0 & 8.0 & \cellcolor{gray!15}10.4 \\
\quad Tokens & 12.5k & 116.9k & 214.1k & 16.2k & 1.9k & 31.7k & 19.8k & \cellcolor{gray!15}30.7k \\
\quad $S$ & 0.026 & 0.022 & 0.031 & 0.007 & 0.022 & 0.058 & 0.023 & \cellcolor{gray!15}\textbf{0.074} \\
\addlinespace[3pt]
\multicolumn{9}{@{}l}{\emph{Qwen3-1.7B}} \\
\quad Calls & 12.7 & 89.0 & 106.4 & 42.5 & 2.9 & 11.0 & 10.2 & \cellcolor{gray!15}10.4 \\
\quad Tokens & 12.6k & 106.3k & 215.2k & 16.9k & 1.5k & 32.1k & 26.5k & \cellcolor{gray!15}31.1k \\
\quad $S$ & 0.027 & 0.018 & 0.038 & 0.007 & 0.027 & 0.038 & 0.026 & \cellcolor{gray!15}\textbf{0.057} \\
\addlinespace[3pt]
\bottomrule
\end{tabular}
\end{table}

\subsection{Experimental Setup}\label{sec:setup}
\paragraph{Models.} We evaluate with twelve open extraction models from nine families, four per scale. The Large models are Nemotron-3-Ultra-550B, Nemotron-3-Super-120B, gpt-oss-120b and DeepSeek-V4.1-Flash; the Medium models are Gemma-4-31B, Qwen3.8-27B, GLM-5.3-Flash and gpt-oss-20b; and the Small models are Domyn-Edge-4B, Qwen3-4B-Instruct, SmolLM3-3B and Qwen3-1.7B, spanning three families and 1.7B--4B parameters. In each run, every method uses the same model as extractor, so differences reflect the method, not the model.

\paragraph{Methods.} CoRefact is compared with the seven baselines from Sect.~\ref{sec:related}, each run with its original prompts. Reasoning modes are disabled for all methods. CoRefact decodes greedily (temperature 0.0) and the baselines use temperature 0.1. CoRefact uses $n = 3$, $m = 1$ and $\tau = 4$.

\paragraph{Evaluation.} Extracted claims are matched one-to-one against the 3,583 gold claims of CoRefact Bench by a judge model, DeepSeek-V4.1-Flash, under the strict rule of Sect.~\ref{sec:dataset}. Judge outputs that cannot be parsed are retried. We report precision, recall and F1, plus recall restricted to gold claims from table rows (R$_{\text{tab}}$) and from prose (R$_{\text{prose}}$).

\paragraph{Cost.} For each method we record LLM calls and prompt tokens per response. Prompt tokens are estimated by re-tokenising each request with a common tokenizer.

\subsection{Extraction Quality}\label{sec:quality}
Table~\ref{tab:permodel} gives F1 and R$_{\text{tab}}$ for every model; averages below are over the four models at each scale. CoRefact achieves the highest F1 on 10 of the 12 models. It leads clearly at both ends of the scale range: on Large models it averages F1 0.510 against 0.467 for the strongest baseline, VeriScore, and on Small models 0.351 against 0.280.

The gains concentrate where structure is. CoRefact has the highest recall on table-derived gold claims on 11 of the 12 models. On Large models it reaches R$_{\text{tab}}$ 0.583, against 0.480 for VeriScore and 0.445 for Claimify, and on Small models 0.391 against 0.228 for Claimify and 0.212 for VeriScore. On prose, CoRefact is close to VeriScore: slightly behind on Large models (0.461 vs.\ 0.468), level on Medium (0.501 each), and ahead on Small (0.319 vs.\ 0.301). By domain, CoRefact has the best F1 on 10 of the 12 models in the tables domain and on 7 of 12 in finance, which mixes prose with tables. On the mostly-prose domains it leads on 5 of 12 (science) and 2 of 12 (general knowledge). The advantage therefore comes from structure-aware segmentation and context assembly, not from better prose extraction.

Medium models are the exception. There, VeriScore leads on average (F1 0.501 vs.\ 0.467), driven by two models discussed in Sect.~\ref{sec:failures}. On the other two, Gemma-4-31B and Qwen3.8-27B, CoRefact ranks first.

\subsection{Cost and Quality per Token}\label{sec:cost}
CoRefact combines the highest extraction quality with a moderate, predictable cost (Table~\ref{tab:cost}). It makes about 10 calls and uses about 31k prompt tokens per response at every scale. That is fewer tokens than VeriScore, the strongest baseline, on every model, and 3--15$\times$ fewer than the multi-stage pipelines SAFE (106k--471k) and Claimify (201k--219k), which it also outperforms in F1. CoRefact's cost depends only on the number of units in a response, so it is the same for every model, whereas SAFE's cost varies widely with the model, from 89 to 390 calls per response.For system engineers, this makes the cost of auditing predictable and easy to plan for.

To summarise quality and cost in one number, we score each method by $S = \text{F1}/\log_{10}(\text{prompt tokens})$. The score weights quality ahead of cost while still penalising expensive pipelines. A plain F1-per-token ratio would favour methods that are cheap regardless of quality. CoRefact obtains the highest $S$ on 7 of the 12 models, including three of the four Large models and all four Small ones (Table~\ref{tab:cost}). Because the score is logarithmic in cost, CoRefact's roughly 20$\times$ higher token count relative to Factcheck-GPT is offset only when its F1 exceeds Factcheck-GPT's by about 1.4$\times$. On Medium models, Factcheck-GPT's single-pass prompt works unusually well; CoRefact's F1 lead on Gemma-4-31B and Qwen3.8-27B (1.19$\times$ and 1.07$\times$) falls below this threshold, and on GLM-5.3-Flash and gpt-oss-20b CoRefact does not lead in F1 (Sect.~\ref{sec:failures}). On Small models, Factcheck-GPT's F1 drops to 0.07--0.30 while CoRefact's stays at 0.26--0.47, so the quality gap dominates.
% TODO: Figure 2 -- F1 vs. log prompt tokens per scale, with the Pareto frontier.

\subsection{Failure Analysis}\label{sec:failures}
\paragraph{Where CoRefact trails.} Among the twelve models, CoRefact is not the best method on gpt-oss-20b and GLM-5.3-Flash. On GLM-5.3-Flash the cause is over-generation: it produces 5,457 claims against 3,583 gold claims, so precision drops (0.387) even though recall is the highest of any method (0.589). Its R$_{\text{tab}}$ and R$_{\text{prose}}$ are also the best of any method.

\paragraph{Multi-stage pipelines on small models.} Claimify's multi-stage design is costly and fragile on small models. On LFM2-1.2B, R1-Distill-Qwen-1.5B and Qwen3-0.6B it consumes about 180--275k prompt tokens and 100--150 calls per response, yet produces almost no claims (F1 at most 0.001). Small models fail its intermediate selection and disambiguation formats, so sentences are discarded before decomposition. CoRefact makes one single-stage call per unit and degrades gradually instead: on the same three models it reaches F1 0.057--0.073 at about 31k tokens.

\section{Conclusion}\label{sec:conclusion}
Claim-level auditing of LLM output requires claims that are accurate, self-contained and affordable to extract. Enterprise answers routinely put their key figures in tables and lists, which existing extractors flatten into malformed sentences or discard. We presented CoRefact, a prompt-only extraction method that segments responses by structure, turns each table row into a unit paired with its header, and resolves references within each call from the surrounding prose. To measure extraction beyond prose, we introduced CoRefact Bench: 3,583 SME-audited gold claims across finance, science, general knowledge and tables, almost half of them drawn from table rows.

Across twelve open models from 1.7B to 550B parameters, CoRefact achieves the highest F1 on 10 and the highest recall on table-derived claims on 11. It does so at about 31k prompt tokens per response, below the strongest baseline and 3--15$\times$ below multi-stage pipelines. Its gains come from structured content, while on prose it remains level with the best existing methods. For information systems engineering, this means claim extraction can be embedded in LLM-based information systems as a routine audit component: it covers structured output, keeps every claim traceable to the response, has a cost that depends only on response structure, and works on self-hostable models. For organisations under audit obligations such as the EU AI Act, auditability can thus be built in rather than added after the fact.

Future work includes combining CoRefact's segmentation and context assembly with fine-tuned extractors, extending unit construction to nested and irregular structures, isolating the contribution of each component through ablation, and validating the judge against human match decisions.

\section{Limitations}\label{sec:limitations}
\paragraph{Prompt-only extraction.} CoRefact and all baselines are prompt-based. We do not compare against fine-tuned extractors such as VeriFastScore~\cite{rajendhran-etal-2025-verifastscore}, which train a model to extract and verify claims in a single pass. Fine-tuning is complementary to CoRefact: a fine-tuned extractor could take CoRefact's units and contexts as input. We leave this combination to future work.

\paragraph{Judge.} Matching is performed by a single judge model, DeepSeek-V4.1-Flash, which was not validated against human match judgements. The same model also appears as one of the extraction models, so its scores in that configuration may be affected by self-preference.

\paragraph{Single runs.} Each configuration was run once. We report no confidence intervals, and the baselines, decoded at temperature 0.1, may vary somewhat across repeated runs.

\paragraph{Benchmark scope.} CoRefact Bench is compact and English-only, and its structured content consists of markdown and HTML tables and flat lists. Some gold claims include context that is absent from the response itself, such as the company named in the source document. Strict one-to-one matching penalises every method equally for these claims, which lowers absolute scores without changing the comparison.

% \section*{Reproducibility and AI Usage Statement}
% \providecommand{\anonlink}{\url{https://anonymous.4open.science/r/CoreFact/}}
% \paragraph{Reproducibility.} The implementation of CoRefact, CoRefact Bench, all baseline runs and results, and the auditing system with its user interface are available in our anonymised repository.\footnote{\anonlink} The repository documents the full experimental configuration, including prompts, decoding settings and evaluation scripts. All experiments were run on NVIDIA H200 and T4 GPUs.

% \paragraph{AI usage.} Large language models are the object of study in this work: they serve as extraction models and as the judge in all experiments (Sect.~\ref{sec:results}). In addition, the authors used an AI assistant to help draft and edit the text, to prepare tables and figures from the experimental outputs, and to check bibliographic references. All numbers reported in the paper are computed directly from the logged experiment outputs. The authors reviewed and take full responsibility for all content.

\section{Contribution to Information Systems Engineering.}
Auditability is a requirement that LLM-based information systems in regulated domains must meet by design, and claim extraction is the component on which claim-level auditing depends. Existing extractors were designed as evaluation tools for prose; they miss facts stated in tables and lists, and their cost is hard to predict. We instead treat claim extraction as a system component with explicit requirements: coverage of structured output, traceability of each claim to its location in the response (Sect.~\ref{sec:method-seg}), cost determined by response structure rather than by the model (Sect.~\ref{sec:cost}), and robustness on self-hostable models (Sect.~\ref{sec:quality}). Our contributions are a method, CoRefact, implemented in an auditing system with a user interface; an expert-audited evaluation artefact, CoRefact Bench; and an evaluation with twelve open models from 1.7B to 550B parameters. Together they show that claim-level auditing can be embedded in LLM-based information systems as a routine control rather than applied after the fact.

% \section{Results}\label{sec:results}
  
% \section{Conclusion}\label{sec:conclusion}

% \section{Limitations}\label{sec:limitations}

\appendix
\section{Results for All Extraction Models}\label{app:all}
Table~\ref{tab:all} reports results for all 25 extraction models on which every method was run, including the twelve models of Tables~\ref{tab:permodel} and~\ref{tab:cost}.
{\scriptsize
\setlength{\tabcolsep}{3.0pt}
\renewcommand{\arraystretch}{1.05}
\begin{longtable}{@{}l cccccccc@{}}
\caption{Per-model results for all 25 extraction models: F1, recall on gold claims from table rows (R$_{\text{tab}}$), prompt tokens per response, and $S = \text{F1}/\log_{10}(\text{prompt tokens})$. Best F1, R$_{\text{tab}}$ and $S$ per model in bold; CoRefact shaded. FC-GPT: Factcheck-GPT.}\label{tab:all}\\
\toprule
Model / metric & FActScore & SAFE & Claimify & AFaCTA & FC-GPT & VeriScore & DnD & \textbf{CoRefact} \\
\midrule
\endfirsthead
\toprule
Model / metric & FActScore & SAFE & Claimify & AFaCTA & FC-GPT & VeriScore & DnD & \textbf{CoRefact} \\
\midrule
\endhead
\bottomrule
\endfoot
\multicolumn{9}{@{}l}{\textbf{Large}} \\
\multicolumn{9}{@{}l}{\emph{Nemotron-3-Ultra-550B}} \\*
\quad F1 & 0.106 & 0.250 & 0.485 & 0.027 & 0.408 & 0.488 & 0.188 & \cellcolor{gray!15}\textbf{0.516} \\*
\quad R$_{\text{tab}}$ & 0.095 & 0.244 & 0.497 & 0.001 & 0.311 & 0.537 & 0.123 & \cellcolor{gray!15}\textbf{0.590} \\*
\quad Tokens & 12.6k & 118.6k & 201.1k & 13.7k & 1.5k & 31.7k & 19.2k & \cellcolor{gray!15}30.7k \\*
\quad $S$ & 0.026 & 0.049 & 0.091 & 0.007 & \textbf{0.129} & 0.108 & 0.044 & \cellcolor{gray!15}0.115 \\
\addlinespace[2pt]
\multicolumn{9}{@{}l}{\emph{Nemotron-3-Super-120B}} \\*
\quad F1 & 0.113 & 0.219 & 0.418 & 0.031 & 0.287 & 0.430 & 0.251 & \cellcolor{gray!15}\textbf{0.494} \\*
\quad R$_{\text{tab}}$ & 0.073 & 0.156 & 0.421 & 0.001 & 0.232 & 0.419 & 0.181 & \cellcolor{gray!15}\textbf{0.556} \\*
\quad Tokens & 12.4k & 110.5k & 206.9k & 16.7k & 1.4k & 31.7k & 19.2k & \cellcolor{gray!15}30.7k \\*
\quad $S$ & 0.028 & 0.043 & 0.079 & 0.007 & 0.091 & 0.096 & 0.059 & \cellcolor{gray!15}\textbf{0.110} \\
\addlinespace[2pt]
\multicolumn{9}{@{}l}{\emph{gpt-oss-120b}} \\*
\quad F1 & 0.097 & 0.198 & 0.462 & 0.026 & 0.339 & 0.460 & 0.259 & \cellcolor{gray!15}\textbf{0.508} \\*
\quad R$_{\text{tab}}$ & 0.060 & 0.207 & 0.433 & 0.000 & 0.332 & 0.462 & 0.311 & \cellcolor{gray!15}\textbf{0.592} \\*
\quad Tokens & 12.8k & 166.7k & 205.3k & 17.8k & 1.3k & 32.1k & 20.1k & \cellcolor{gray!15}31.1k \\*
\quad $S$ & 0.024 & 0.038 & 0.087 & 0.006 & 0.109 & 0.102 & 0.060 & \cellcolor{gray!15}\textbf{0.113} \\
\addlinespace[2pt]
\multicolumn{9}{@{}l}{\emph{DeepSeek-V4.1-Flash}} \\*
\quad F1 & 0.111 & 0.236 & 0.407 & 0.028 & 0.230 & 0.488 & 0.044 & \cellcolor{gray!15}\textbf{0.522} \\*
\quad R$_{\text{tab}}$ & 0.065 & 0.217 & 0.430 & 0.001 & 0.202 & 0.502 & 0.004 & \cellcolor{gray!15}\textbf{0.593} \\*
\quad Tokens & 12.8k & 122.5k & 212.5k & 15.8k & 2.1k & 32.1k & 20.1k & \cellcolor{gray!15}31.1k \\*
\quad $S$ & 0.027 & 0.046 & 0.076 & 0.007 & 0.069 & 0.108 & 0.010 & \cellcolor{gray!15}\textbf{0.116} \\
\addlinespace[2pt]
\midrule
\multicolumn{9}{@{}l}{\textbf{Medium}} \\
\multicolumn{9}{@{}l}{\emph{Gemma-4-31B}} \\*
\quad F1 & 0.114 & 0.247 & 0.493 & 0.032 & 0.458 & 0.510 & 0.276 & \cellcolor{gray!15}\textbf{0.547} \\*
\quad R$_{\text{tab}}$ & 0.056 & 0.277 & 0.491 & 0.001 & 0.396 & 0.549 & 0.338 & \cellcolor{gray!15}\textbf{0.651} \\*
\quad Tokens & 13.6k & 147.3k & 204.3k & 15.2k & 1.4k & 32.9k & 21.0k & \cellcolor{gray!15}31.9k \\*
\quad $S$ & 0.028 & 0.048 & 0.093 & 0.008 & \textbf{0.146} & 0.113 & 0.064 & \cellcolor{gray!15}0.121 \\
\addlinespace[2pt]
\multicolumn{9}{@{}l}{\emph{Qwen3.8-27B}} \\*
\quad F1 & 0.120 & 0.229 & 0.475 & 0.030 & 0.502 & 0.528 & 0.174 & \cellcolor{gray!15}\textbf{0.538} \\*
\quad R$_{\text{tab}}$ & 0.086 & 0.223 & 0.475 & 0.001 & 0.441 & 0.598 & 0.190 & \cellcolor{gray!15}\textbf{0.633} \\*
\quad Tokens & 12.8k & 132.9k & 203.9k & 15.3k & 1.4k & 32.1k & 20.1k & \cellcolor{gray!15}31.1k \\*
\quad $S$ & 0.029 & 0.045 & 0.089 & 0.007 & \textbf{0.160} & 0.117 & 0.040 & \cellcolor{gray!15}0.120 \\
\addlinespace[2pt]
\multicolumn{9}{@{}l}{\emph{GLM-5.3-Flash}} \\*
\quad F1 & 0.106 & 0.145 & 0.188 & 0.030 & 0.484 & \textbf{0.524} & 0.084 & \cellcolor{gray!15}0.467 \\*
\quad R$_{\text{tab}}$ & 0.076 & 0.327 & 0.427 & 0.000 & 0.418 & 0.575 & 0.028 & \cellcolor{gray!15}\textbf{0.640} \\*
\quad Tokens & 12.8k & 471.1k & 219.4k & 35.9k & 1.4k & 32.1k & 20.1k & \cellcolor{gray!15}31.1k \\*
\quad $S$ & 0.026 & 0.026 & 0.035 & 0.007 & \textbf{0.154} & 0.116 & 0.020 & \cellcolor{gray!15}0.104 \\
\addlinespace[2pt]
\multicolumn{9}{@{}l}{\emph{gpt-oss-20b}} \\*
\quad F1 & 0.110 & 0.172 & 0.393 & 0.027 & 0.318 & \textbf{0.440} & 0.270 & \cellcolor{gray!15}0.314 \\*
\quad R$_{\text{tab}}$ & 0.059 & 0.146 & 0.353 & 0.001 & 0.266 & \textbf{0.408} & 0.224 & \cellcolor{gray!15}0.069 \\*
\quad Tokens & 12.8k & 152.5k & 203.5k & 15.9k & 1.4k & 32.1k & 20.1k & \cellcolor{gray!15}31.1k \\*
\quad $S$ & 0.027 & 0.033 & 0.074 & 0.006 & \textbf{0.101} & 0.098 & 0.063 & \cellcolor{gray!15}0.070 \\
\addlinespace[2pt]
\midrule
\multicolumn{9}{@{}l}{\textbf{Small}} \\
\multicolumn{9}{@{}l}{\emph{Domyn-Small}} \\*
\quad F1 & 0.116 & 0.151 & 0.150 & 0.029 & 0.191 & 0.306 & 0.150 & \cellcolor{gray!15}\textbf{0.359} \\*
\quad R$_{\text{tab}}$ & 0.076 & 0.090 & 0.080 & 0.001 & 0.108 & 0.210 & 0.138 & \cellcolor{gray!15}\textbf{0.369} \\*
\quad Tokens & 12.8k & 147.2k & 274.9k & 15.5k & 1.9k & 32.1k & 20.1k & \cellcolor{gray!15}31.1k \\*
\quad $S$ & 0.028 & 0.029 & 0.028 & 0.007 & 0.058 & 0.068 & 0.035 & \cellcolor{gray!15}\textbf{0.080} \\
\addlinespace[2pt]
\multicolumn{9}{@{}l}{\emph{Domyn-Edge-4B}} \\*
\quad F1 & 0.079 & 0.107 & 0.083 & 0.031 & 0.175 & 0.275 & 0.126 & \cellcolor{gray!15}\textbf{0.340} \\*
\quad R$_{\text{tab}}$ & 0.018 & 0.089 & 0.240 & 0.001 & 0.058 & 0.180 & 0.049 & \cellcolor{gray!15}\textbf{0.385} \\*
\quad Tokens & 12.8k & 252.7k & 208.5k & 16.2k & 2.2k & 32.1k & 20.1k & \cellcolor{gray!15}31.1k \\*
\quad $S$ & 0.019 & 0.020 & 0.016 & 0.007 & 0.052 & 0.061 & 0.029 & \cellcolor{gray!15}\textbf{0.076} \\
\addlinespace[2pt]
\multicolumn{9}{@{}l}{\emph{Qwen3-4B-Instruct}} \\*
\quad F1 & 0.117 & 0.175 & 0.363 & 0.032 & 0.303 & 0.409 & 0.073 & \cellcolor{gray!15}\textbf{0.472} \\*
\quad R$_{\text{tab}}$ & 0.066 & 0.109 & 0.372 & 0.001 & 0.243 & 0.345 & 0.010 & \cellcolor{gray!15}\textbf{0.502} \\*
\quad Tokens & 11.6k & 136.0k & 205.5k & 16.0k & 1.7k & 32.1k & 20.1k & \cellcolor{gray!15}31.1k \\*
\quad $S$ & 0.029 & 0.034 & 0.068 & 0.008 & 0.094 & 0.091 & 0.017 & \cellcolor{gray!15}\textbf{0.105} \\
\addlinespace[2pt]
\multicolumn{9}{@{}l}{\emph{Nemotron-Nano-4B}} \\*
\quad F1 & 0.058 & 0.067 & 0.067 & 0.030 & 0.028 & 0.055 & 0.090 & \cellcolor{gray!15}\textbf{0.172} \\*
\quad R$_{\text{tab}}$ & 0.025 & 0.025 & 0.031 & 0.001 & 0.001 & 0.114 & 0.037 & \cellcolor{gray!15}\textbf{0.192} \\*
\quad Tokens & 12.6k & 229.0k & 203.0k & 36.0k & 2.3k & 31.7k & 19.8k & \cellcolor{gray!15}30.7k \\*
\quad $S$ & 0.014 & 0.013 & 0.013 & 0.007 & 0.008 & 0.012 & 0.021 & \cellcolor{gray!15}\textbf{0.038} \\
\addlinespace[2pt]
\multicolumn{9}{@{}l}{\emph{Qwen2.5-3B}} \\*
\quad F1 & 0.088 & 0.070 & 0.059 & 0.022 & 0.132 & 0.283 & 0.131 & \cellcolor{gray!15}\textbf{0.350} \\*
\quad R$_{\text{tab}}$ & 0.057 & 0.019 & 0.025 & 0.001 & 0.038 & 0.166 & 0.089 & \cellcolor{gray!15}\textbf{0.340} \\*
\quad Tokens & 12.6k & 139.9k & 242.3k & 13.9k & 1.7k & 32.1k & 22.7k & \cellcolor{gray!15}31.1k \\*
\quad $S$ & 0.021 & 0.014 & 0.011 & 0.005 & 0.041 & 0.063 & 0.030 & \cellcolor{gray!15}\textbf{0.078} \\
\addlinespace[2pt]
\multicolumn{9}{@{}l}{\emph{Llama-3.2-3B}} \\*
\quad F1 & 0.015 & 0.050 & 0.020 & 0.000 & 0.022 & \textbf{0.219} & 0.097 & \cellcolor{gray!15}0.191 \\*
\quad R$_{\text{tab}}$ & 0.033 & 0.044 & 0.005 & 0.000 & 0.001 & 0.363 & 0.095 & \cellcolor{gray!15}\textbf{0.392} \\*
\quad Tokens & 12.1k & 1072.3k & 191.5k & 0.2k & 2.2k & 31.7k & 21.1k & \cellcolor{gray!15}30.7k \\*
\quad $S$ & 0.004 & 0.008 & 0.004 & 0.000 & 0.007 & \textbf{0.049} & 0.022 & \cellcolor{gray!15}0.043 \\
\addlinespace[2pt]
\multicolumn{9}{@{}l}{\emph{SmolLM3-3B}} \\*
\quad F1 & 0.107 & 0.113 & 0.163 & 0.031 & 0.071 & 0.263 & 0.099 & \cellcolor{gray!15}\textbf{0.333} \\*
\quad R$_{\text{tab}}$ & 0.044 & 0.037 & 0.160 & 0.001 & 0.011 & 0.207 & 0.045 & \cellcolor{gray!15}\textbf{0.399} \\*
\quad Tokens & 12.5k & 116.9k & 214.1k & 16.2k & 1.9k & 31.7k & 19.8k & \cellcolor{gray!15}30.7k \\*
\quad $S$ & 0.026 & 0.022 & 0.031 & 0.007 & 0.022 & 0.058 & 0.023 & \cellcolor{gray!15}\textbf{0.074} \\
\addlinespace[2pt]
\multicolumn{9}{@{}l}{\emph{Granite-4.0-micro}} \\*
\quad F1 & 0.081 & 0.129 & 0.238 & 0.032 & 0.143 & 0.277 & 0.168 & \cellcolor{gray!15}\textbf{0.326} \\*
\quad R$_{\text{tab}}$ & 0.063 & 0.108 & 0.190 & 0.001 & 0.087 & 0.238 & 0.096 & \cellcolor{gray!15}\textbf{0.423} \\*
\quad Tokens & 12.5k & 156.3k & 213.0k & 13.9k & 1.4k & 31.7k & 38.1k & \cellcolor{gray!15}30.7k \\*
\quad $S$ & 0.020 & 0.025 & 0.045 & 0.008 & 0.046 & 0.062 & 0.037 & \cellcolor{gray!15}\textbf{0.073} \\
\addlinespace[2pt]
\multicolumn{9}{@{}l}{\emph{LFM2-2.6B}} \\*
\quad F1 & 0.062 & 0.102 & 0.003 & 0.004 & 0.141 & 0.125 & 0.076 & \cellcolor{gray!15}\textbf{0.154} \\*
\quad R$_{\text{tab}}$ & 0.064 & 0.079 & 0.001 & 0.000 & 0.048 & 0.088 & 0.078 & \cellcolor{gray!15}\textbf{0.182} \\*
\quad Tokens & 12.4k & 291.0k & 181.2k & 0.4k & 2.2k & 32.8k & 22.1k & \cellcolor{gray!15}31.8k \\*
\quad $S$ & 0.015 & 0.019 & 0.001 & 0.002 & \textbf{0.042} & 0.028 & 0.017 & \cellcolor{gray!15}0.034 \\
\addlinespace[2pt]
\multicolumn{9}{@{}l}{\emph{Granite-3.3-2B}} \\*
\quad F1 & 0.067 & 0.104 & 0.085 & 0.030 & 0.141 & 0.189 & 0.146 & \cellcolor{gray!15}\textbf{0.220} \\*
\quad R$_{\text{tab}}$ & 0.054 & 0.088 & 0.059 & 0.001 & 0.079 & 0.192 & 0.100 & \cellcolor{gray!15}\textbf{0.267} \\*
\quad Tokens & 16.2k & 245.3k & 241.9k & 18.2k & 2.1k & 37.5k & 25.1k & \cellcolor{gray!15}36.2k \\*
\quad $S$ & 0.016 & 0.019 & 0.016 & 0.007 & 0.042 & 0.041 & 0.033 & \cellcolor{gray!15}\textbf{0.048} \\
\addlinespace[2pt]
\multicolumn{9}{@{}l}{\emph{Qwen3-1.7B}} \\*
\quad F1 & 0.112 & 0.093 & 0.201 & 0.030 & 0.085 & 0.173 & 0.115 & \cellcolor{gray!15}\textbf{0.258} \\*
\quad R$_{\text{tab}}$ & 0.048 & 0.021 & 0.146 & 0.002 & 0.022 & 0.118 & 0.063 & \cellcolor{gray!15}\textbf{0.279} \\*
\quad Tokens & 12.6k & 106.3k & 215.2k & 16.9k & 1.5k & 32.1k & 26.5k & \cellcolor{gray!15}31.1k \\*
\quad $S$ & 0.027 & 0.019 & 0.038 & 0.007 & 0.027 & 0.038 & 0.026 & \cellcolor{gray!15}\textbf{0.057} \\
\addlinespace[2pt]
\multicolumn{9}{@{}l}{\emph{Qwen2.5-1.5B}} \\*
\quad F1 & 0.074 & 0.088 & 0.003 & 0.032 & 0.073 & 0.144 & 0.056 & \cellcolor{gray!15}\textbf{0.180} \\*
\quad R$_{\text{tab}}$ & 0.059 & 0.056 & 0.001 & 0.002 & 0.009 & 0.076 & 0.018 & \cellcolor{gray!15}\textbf{0.143} \\*
\quad Tokens & 12.6k & 241.4k & 197.4k & 14.7k & 1.6k & 32.1k & 53.0k & \cellcolor{gray!15}31.1k \\*
\quad $S$ & 0.018 & 0.016 & 0.001 & 0.008 & 0.023 & 0.032 & 0.012 & \cellcolor{gray!15}\textbf{0.040} \\
\addlinespace[2pt]
\multicolumn{9}{@{}l}{\emph{R1-Distill-Qwen-1.5B}} \\*
\quad F1 & 0.044 & 0.029 & 0.000 & 0.022 & 0.038 & 0.066 & 0.044 & \cellcolor{gray!15}\textbf{0.072} \\*
\quad R$_{\text{tab}}$ & 0.005 & 0.004 & 0.000 & 0.000 & 0.002 & 0.081 & 0.008 & \cellcolor{gray!15}\textbf{0.083} \\*
\quad Tokens & 12.6k & 82.9k & 178.9k & 13.0k & 2.5k & 32.1k & 52.3k & \cellcolor{gray!15}31.1k \\*
\quad $S$ & 0.011 & 0.006 & 0.000 & 0.005 & 0.011 & 0.015 & 0.009 & \cellcolor{gray!15}\textbf{0.016} \\
\addlinespace[2pt]
\multicolumn{9}{@{}l}{\emph{LFM2-1.2B}} \\*
\quad F1 & 0.070 & 0.052 & 0.000 & 0.029 & 0.063 & 0.054 & 0.032 & \cellcolor{gray!15}\textbf{0.073} \\*
\quad R$_{\text{tab}}$ & 0.045 & 0.030 & 0.000 & 0.001 & 0.010 & \textbf{0.086} & 0.008 & \cellcolor{gray!15}0.043 \\*
\quad Tokens & 12.3k & 265.5k & 180.2k & 14.3k & 1.9k & 32.8k & 56.8k & \cellcolor{gray!15}31.8k \\*
\quad $S$ & 0.017 & 0.010 & 0.000 & 0.007 & \textbf{0.019} & 0.012 & 0.007 & \cellcolor{gray!15}0.016 \\
\addlinespace[2pt]
\multicolumn{9}{@{}l}{\emph{Llama-3.2-1B}} \\*
\quad F1 & 0.000 & 0.000 & 0.014 & 0.025 & 0.023 & \textbf{0.076} & 0.025 & \cellcolor{gray!15}0.068 \\*
\quad R$_{\text{tab}}$ & 0.000 & 0.000 & 0.021 & 0.001 & 0.001 & 0.140 & 0.014 & \cellcolor{gray!15}\textbf{0.150} \\*
\quad Tokens & 12.2k & 754.6k & 244.0k & 16.0k & 2.3k & 31.7k & 26.3k & \cellcolor{gray!15}30.7k \\*
\quad $S$ & 0.000 & 0.000 & 0.003 & 0.006 & 0.007 & \textbf{0.017} & 0.006 & \cellcolor{gray!15}0.015 \\
\addlinespace[2pt]
\multicolumn{9}{@{}l}{\emph{Qwen3-0.6B}} \\*
\quad F1 & 0.054 & 0.049 & 0.000 & 0.030 & 0.042 & 0.038 & \textbf{0.075} & \cellcolor{gray!15}0.057 \\*
\quad R$_{\text{tab}}$ & 0.011 & 0.007 & 0.000 & 0.001 & 0.006 & 0.010 & 0.021 & \cellcolor{gray!15}\textbf{0.040} \\*
\quad Tokens & 12.6k & 152.3k & 179.8k & 14.1k & 1.8k & 32.1k & 24.4k & \cellcolor{gray!15}31.1k \\*
\quad $S$ & 0.013 & 0.009 & 0.000 & 0.007 & 0.013 & 0.008 & \textbf{0.017} & \cellcolor{gray!15}0.013 \\
\addlinespace[2pt]
\multicolumn{9}{@{}l}{\emph{Qwen2.5-0.5B}} \\*
\quad F1 & 0.021 & 0.018 & 0.000 & \textbf{0.029} & 0.027 & 0.022 & 0.000 & \cellcolor{gray!15}0.020 \\*
\quad R$_{\text{tab}}$ & \textbf{0.010} & 0.009 & 0.000 & 0.001 & 0.002 & 0.008 & 0.000 & \cellcolor{gray!15}0.004 \\*
\quad Tokens & 12.6k & 491.6k & 225.5k & 14.8k & 1.5k & 32.1k & 60.4k & \cellcolor{gray!15}31.1k \\*
\quad $S$ & 0.005 & 0.003 & 0.000 & 0.007 & \textbf{0.009} & 0.005 & 0.000 & \cellcolor{gray!15}0.004 \\
\addlinespace[2pt]
\end{longtable}
}

\bibliographystyle{splncs04}
\bibliography{references}
\end{document}